\documentclass{article} 
\usepackage{iclr2027_conference,times}

\usepackage{times}

\usepackage{amsmath,amsfonts,bm}

\def\eqref#1{equation~\ref{#1}}

\def\1{\bm{1}}

\DeclareMathAlphabet{\mathsfit}{\encodingdefault}{\sfdefault}{m}{sl}
\SetMathAlphabet{\mathsfit}{bold}{\encodingdefault}{\sfdefault}{bx}{n}

\usepackage[utf8]{inputenc}
\usepackage[T1]{fontenc}
\usepackage{microtype}
\usepackage{amsmath}
\usepackage{amssymb}
\usepackage{amsthm}
\usepackage{mathtools}
\usepackage{booktabs}
\usepackage{array}
\usepackage{graphicx}
\usepackage{xcolor}
\usepackage{algorithm}
\usepackage{wrapfig}
\usepackage{algpseudocode}
\usepackage{subcaption}
\usepackage{tikz}
\usetikzlibrary{arrows.meta,backgrounds,calc,decorations.pathreplacing,fit,positioning,shapes.geometric}
\usepackage{hyperref}
\usepackage{url}
\newcolumntype{L}[1]{>{\raggedright\arraybackslash}p{#1}}

\theoremstyle{definition}

\theoremstyle{remark}

\definecolor{relblue}{HTML}{2563EB}
\definecolor{relgreen}{HTML}{047857}
\definecolor{relpurple}{HTML}{6D28D9}
\definecolor{relgray}{HTML}{526174}
\definecolor{relred}{HTML}{DC2626}
\definecolor{relamber}{HTML}{D97706}
\hypersetup{
	colorlinks=true,
	linkcolor=relblue,
	citecolor=relgreen,
	urlcolor=relblue
}

\newcommand{\LeWM}{\textsc{LeWM}}
\newcommand{\goalset}{\mathcal{G}}

\title{Beyond Single Goal Images: Learning Goal \\ Metrics for LeWorldModel Planning}

\author{Marc H\"oftmann, Jan Robine \& Stefan Harmeling\\
	Department of Computer Science, Technical University of Dortmund, Germany\\
	Lamarr Institute for Machine Learning and Artificial Intelligence\\
	\texttt{\{marc.hoeftmann,jan.robine,stefan.harmeling\}@tu-dortmund.de}}

\newif\ifpreprint
\preprinttrue 
\ifpreprint\iclrfinalcopy\fi
\begin{document}

\maketitle
\ifpreprint\lhead{Preprint}\fi

\begin{abstract}
	
	A single goal image shows both task-relevant information and incidental visual details,
	although many visually different outcomes may solve the same task. We extend LeWorldModel (\LeWM) to plan toward sets of successful outcomes by separating predictive representations from goal-specific cost evaluation. We freeze the encoder and action-conditioned latent dynamics and learn a goal projector, used as either a linear map or a nonlinear network. The distance between a projected latent vector and the mean of projected goal examples defines the planning cost. Training combines compactness of successful examples with distribution regularization, temporal ordering along goal-reaching trajectories, and preferences for demonstrated action sequences over corrupted alternatives. The resulting cost integrates naturally into the existing latent model-predictive-control procedure without modifying the world model. Across three world-model seeds, the nonlinear projector achieves mean success rates of $90.8\%$, $100.0\%$, and $52.3\%$ on Push-T, Two-Rooms, and OGBench-Cube, respectively. It surpasses both single-goal-image LeWorldModel planning and latent 1-nearest-neighbor goal-set planning, improving over the latter by $15.2$, $26.7$, and $10.0$ percentage points under the same evaluation protocol. These results support learning task-specific planning costs while preserving a shared predictive representation.

\end{abstract}

\section{Introduction}
\label{sec:introduction}

World models compress observations into a latent state and predict how actions
change that state, allowing control by planning in imagination
\citep{ha2018world,hafner2023mastering,robine2023transformer}. A particularly
simple approach for visual control is goal-image conditioning. Given a current
observation $x_t$ and an image $x_g$ of the desired future, the planner searches
for an action sequence where the final predicted latent should resemble the encoding of $z_g  = f_\phi(x_g)$.
LeWorldModel (\LeWM) follows this approach while learning its encoder $f_\phi$ and latent
dynamics $g_\phi$ jointly from reward-free offline trajectories
\citep{maes2026leworldmodel}. Consequently, the learned model can be reused
for many start and goal pairs. Visual control has previously combined action-conditioned prediction with MPC in pixel or latent space, while other methods learn task-relevant distances for image-goal planning \citep{finn2017deep, hafner2019learning, srinivas2018universal, tian2020model}.

\begin{figure}[h]
	\centering
	\includegraphics[width=\linewidth]{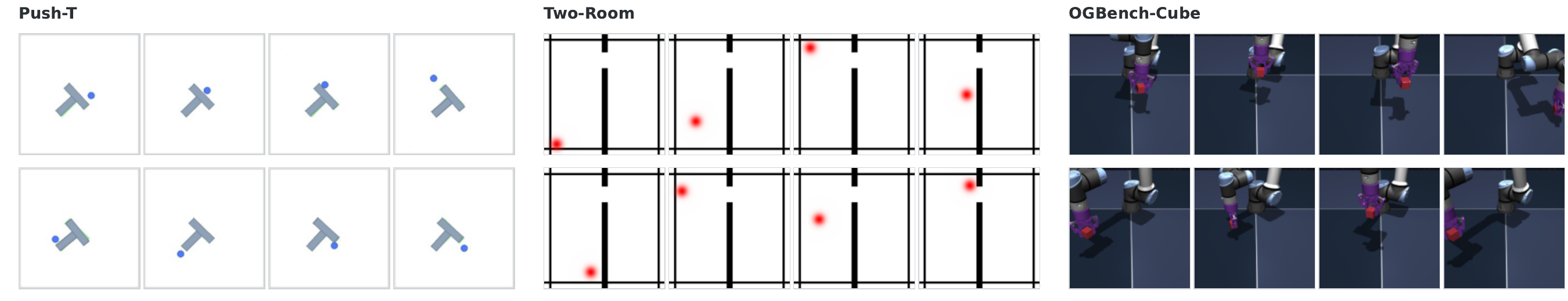}
	\caption{\textbf{Many Images can Satisfy a Goal.} In Push-T, agent position
		varies after the T-object is aligned. In Two-Room, the agent may occupy
		different locations in the left room. In OGBench-Cube, object and arm poses
		vary while the cube is lifted.}
	\label{fig:goal-images}
\end{figure}

An image, however, is usually more specific than a task. ``\emph{Push an object to
	the target location}'' constrains the object's position and angle but ultimately not the
agent's final location. ``\emph{Pick up the object}'' constrains the object's height but allows many joint configurations and object positions. In each
case, many visually distinct states are equally successful. Related approaches represent tasks through goal sets or distributions, or through collections of successful outcomes, rather than using a single target state \citep{conkey2020planning, nasiriany2021disco, pavlasek2023ready, eysenbach2021replacing}. Matching the future exactly to one goal image asks the planner to reproduce both the task-relevant variables but also
incidental details of that given example.

This motivates our core design principle: \emph{Plan in latent space but
evaluate cost in goal space}. Prior task-aware representation methods often modify the predictive or control representation itself \citep{nair2020goal,hansen2022bisimulation}.
Our separation instead preserves the predictive latent space and learns only a goal-specific geometry. Because for planning, environment details still matter for accurately predicting action consequences. 
A goal space, however, should instead discard details
that are not relevant for the specific task. We therefore freeze the \LeWM{} encoder and latent dynamics.

\begin{figure}[t]
	\centering
	\includegraphics[width=140mm]{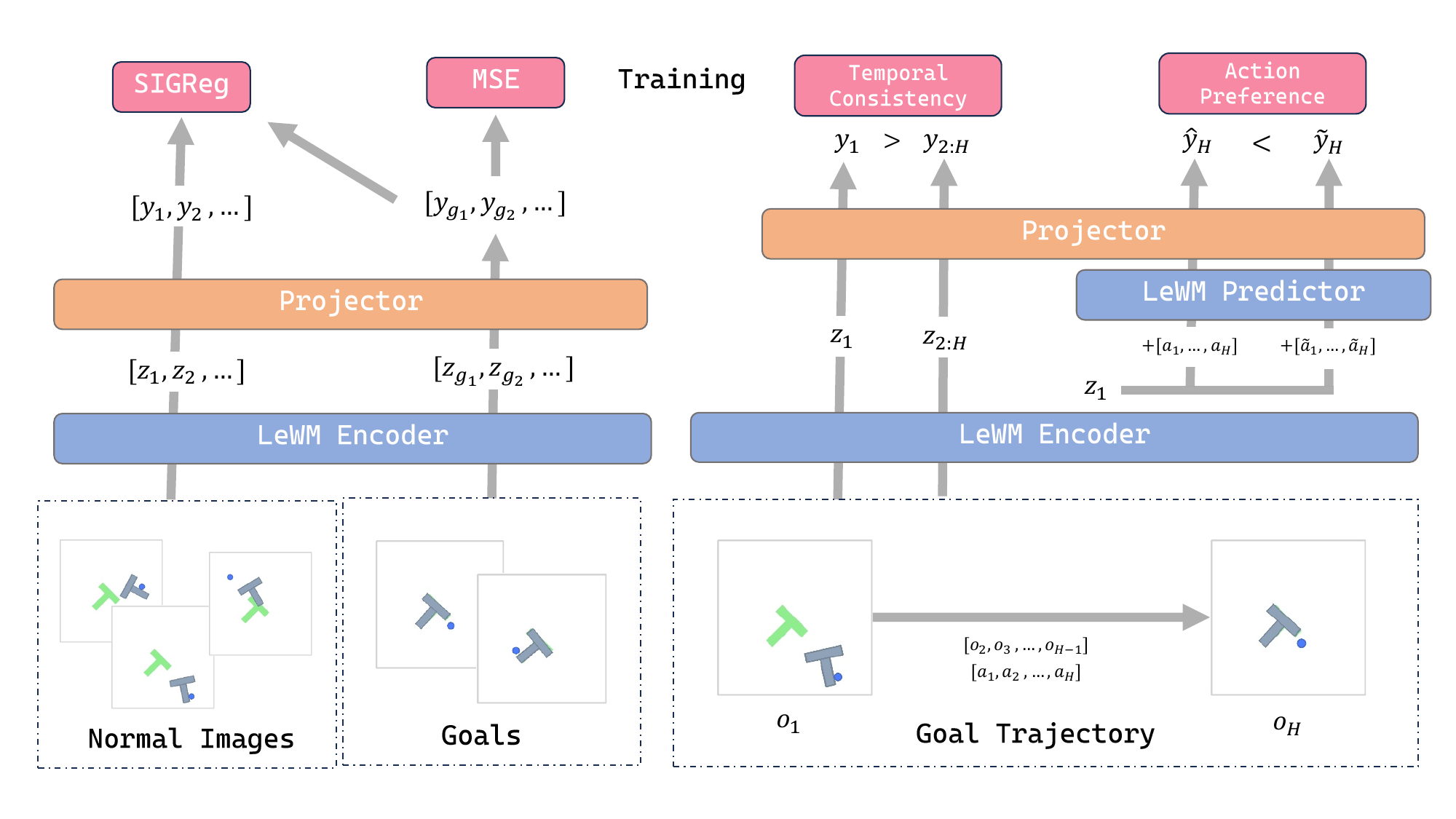}
	\caption{\textbf{Training Objectives.} We train the goal projector with four objectives. MSE brings goal representations toward their mean $\frac{1}{N}\sum_{i=1}^{N}y_{g_i}$ which becomes the goal vector. Normal images prevent representation collapse via SIGReg. Then, goal trajectories are used to structure the goal space. Temporal consistency encourages lower cost (distance to goal vector) for later states in goal-reaching trajectories and action-preference learning favors predicted outcomes of demonstrated action sequences over perturbed alternatives. The notation $y_1 > y_2$ denotes that $y_1$ should have a higher distance to the goal than $y_2$. \LeWM{} components remain frozen during optimization.}
	\label{fig:method-fig-full}
\end{figure}

\textbf{Contributions.} We make three contributions:
\begin{itemize}
	\item We formulate goal-tasks as a separation between
	latent and goal space representations. A shared latent world model predicts
	future latents, while a goal space identifies equivalent outcomes and tracks progress toward success.
	\item We introduce a \LeWM{} adapter that evaluates cost using goal images and environment trajectories. In total, the extensions include a learned projector network, an MSE loss objective, SIGReg regularization, two dynamics-based losses and one goal vector.
	\item We provide a paired evaluation over three environments and three
	independently trained world models, comparing the learned representation
	with vanilla image-conditioned \LeWM{}, latent 1-, 3-, and 5-NN, a
	latent mean estimator, and a randomly initialized projector. We extend success
	rates with per-episode outcomes and report additional ablations.
\end{itemize}

\section{Related Work}
\label{sec:related}

\paragraph{World models and latent planning.}
World models learn predictive environment dynamics and use the model for
policy learning or online trajectory optimization
\citep{ha2018world,hafner2023mastering}. Transformer-based latent models can
learn effective dynamics from comparatively small datasets
\citep{micheli2022transformers, robine2023transformer}. Visual planning methods have additionally learned representations or distances suited to reaching image goals, including Universal Planning Networks and MBOLD \citep{srinivas2018universal, tian2020model}. \LeWM{} is a reward-free joint-embedding predictive architecture whose encoder and action-conditioned predictor are trained end-to-end with SIGReg \citep{maes2026leworldmodel}. In contrast to methods that adapt the predictive representation, we freeze LEWM completely and learn only how predicted states should be evaluated.

\paragraph{Goal-conditioned control and goal sets.}
Goal-conditioned policies and value functions commonly condition on a state, image, or learned goal embedding \citep{schaul2015universal,andrychowicz2017hindsight,nasiriany2019planning}.
Related work has generalized this approach to goal distributions or sets \citep{conkey2020planning, nasiriany2021disco, pavlasek2023ready}, while successful-outcome examples have been used to infer rewards or control objectives \citep{xie2018few, eysenbach2021replacing}. We likewise assume that many observations can satisfy one goal, but instead learn which variation within the success set should be ignored. The resulting goal set is compressed to a task-specific metric and one center, while the original MPC procedure remains unchanged.

\paragraph{Task-relevant metric learning.}
Task-aware representations can suppress distinctions irrelevant to a goal, for example through goal-aware prediction or goal-conditioned abstractions \citep{nair2020goal, hansen2022bisimulation}. Our linear projectors are closely related to metric learning from equivalence constraints. Its terminal cost is a positive-semidefinite Mahalanobis distance centered at the latent goal mean \citep{bar2005learning, globerson2005metric}. 
Compacting successful examples alone admits a trivial constant representation, so we employ SIGReg, following the broader invariance/anti-collapse principle used in VICReg-style representation learning \citep{bardes2021vicreg, balestriero2025lejepa}. The key distinction is that the predictive latent space remains shared and task-agnostic, while only the evaluation space is goal-specific.

\begin{figure}[t]
	\centering
	\includegraphics[width=\linewidth]{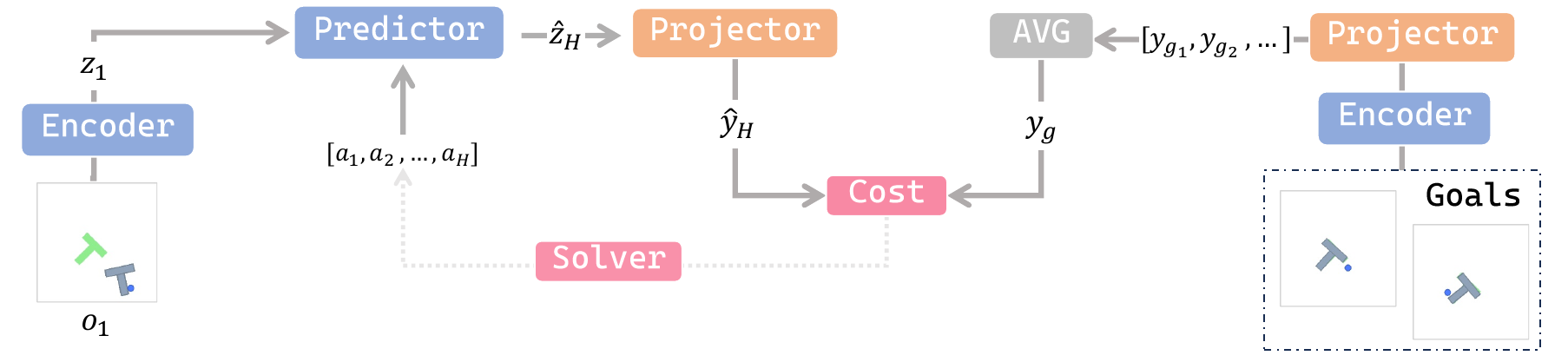}
	\caption{\textbf{Latent Planning and Cost Estimation.} \LeWM{} gets an initial image $o_1$ and action sequence $[a_1, \dots, a_H]$ and then predict the future's latent outcome $\hat{z}_H$. This vector is projected to the goal space as $\hat{y}_H$ and compared to the mean vector $y_g$ of projected goal images.}
	\label{fig:planning}
\end{figure}

\section{Goal-Set Invariance}
\label{sec:problem}

Let $s\in\mathcal{S}$ denote the environment state, $x=o(s)$ its image observation, and
$i:\mathcal{S}\rightarrow\{0,1\}$ the task's binary success indicator. The goal is
the set of all successful states,
\begin{equation}
	\goalset = \{s\in\mathcal{S}: i(s)=1\}.
	\label{eq:goal-set}
\end{equation}
A goal image $x_g=o(s_g)$ represents only one member $s_g\in\goalset$. It shows
one successful outcome, but does not specify which of its visual details are
required by the task. Within $\goalset$, any variation that leaves the success indicator $i$ unchanged
is irrelevant to success. All elements of $\goalset$ should therefore be treated
as interchangeable outcomes even when their images look different.

\paragraph{Desired goal space geometry.}
Let
$z=f_\phi(o(s))$ denote the latent of state $s$ under a frozen world-model
encoder. Image-conditioned planning targets the single point $z_g$. For a
set-valued goal, we instead seek a task-specific mapping $h_\theta$ for which
\begin{equation}
	s_i,s_j\in\goalset
	\quad\Longrightarrow\quad
	h_\theta(z(s_i)) \approx h_\theta(z(s_j)).
	\label{eq:goal-invariance}
\end{equation}
Which variations should disappear is itself goal-dependent. A difference that
is irrelevant for one goal set can determine membership in another. Throughout, $h_\theta$ denotes the learned projector specifically for the current set $\goalset$. A constant function
would satisfy Eq. \ref{eq:goal-invariance} trivially, however, so representations of ordinary states must also keep variation.

\section{Method}
\label{sec:method}

First, we start with a short recap on the underlying world model.
\LeWM{} is trained from reward-free sequences of images and actions. An encoder
$f_\phi$ maps an RGB observation to a latent $z_t=f_\phi(x_t)$, and an
action-conditioned predictor models the next embedding,
\begin{equation}
	\hat z_{t+1}=g_\phi(z_{\leq t},a_{\leq t}).
\end{equation}
Encoder and predictor are jointly trained with next-latent mean-squared error
and SIGReg regularization on encoder embeddings~\citep{maes2026leworldmodel}. At control time,
\LeWM{} performs latent model-predictive control with the Cross-Entropy Method
(CEM)~\citep{rubinstein2004cross}. Given a planning horizon $H$, CEM samples
action sequences $a_{0:H-1}$. The predictor rolls each sequence forward from
the current latent to the final prediction $\hat z_H$, which is scored against
the encoding of a provided goal image. We refer to this score as the
\emph{cost}, defined as
\begin{equation}
	C_{\mathrm{LeWM}}(z, x_g)
	=\frac{1}{d_z}\lVert z -f_\phi(x_g)\rVert_2^2.
	\label{eq:lewm-cost}
\end{equation}
Therefore, its latent space predicts action-conditioned futures and also
measures their distance to the goal image. Architecture and planning
details of the original \LeWM{} pipeline, that we also use, are given in
Appendix~\ref{app:lewm-details}. We introduce the goal-space extension next.

\begin{figure}[t]
	\centering
	\includegraphics[width=\linewidth]{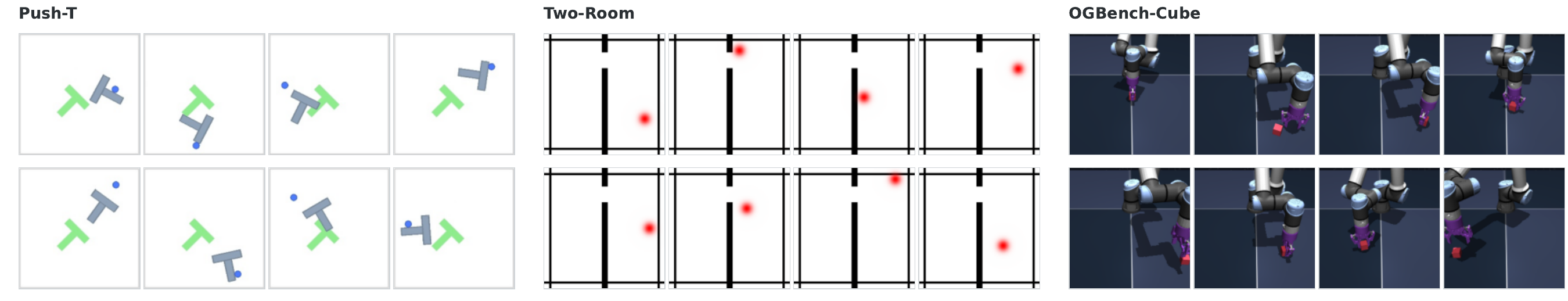}
	\caption{\textbf{Evaluation.} Episode starting positions from the evaluation
		suites are selected for diversity. Push-T varies agent and block position.
		Two-Room starts lie in the right room, and OGBench-Cube starts contain a
		resting, ungrasped object.}
	\label{fig:start-images}
\end{figure}

\subsection{Learning a goal-space projector}

We freeze the \LeWM{} encoder $f_\phi$ and action-conditioned
predictor $g_\phi$. Let $\mathcal D_g$ and $\mathcal D_x$ denote the
distributions of goal latents and ordinary image latents,
respectively. We learn a goal-specific projector
$h_\theta:\mathbb R^{d_z}\rightarrow\mathbb R^{d_g}$, implemented
as either a linear projector or an MLP. Its goal center and planning
cost are 
\begin{equation}
	y_g=\mathbb E_{z^+\sim\mathcal D_g}[h_\theta(z^+)],
	\qquad
	C_{\mathrm{goal}}(z)
	=\frac{1}{d_g}\|h_\theta(z)-y_g\|_2^2.
	\label{eq:goal-center-cost}
\end{equation}
In the following, we distinguish image-based objectives, which learn similarity among
outcomes, from trajectory-based objectives, which
consider progress and action preferences towards the goal.

\paragraph{Image-based Objectives.}
We contract the representations of successful outcomes by
\begin{equation}
	\mathcal L_{\mathrm{compact}}
	=
	\frac{1}{d_g}
	\mathbb E_{z^+\sim\mathcal D_g}
	\left[\|h_\theta(z^+)-y_g\|_2^2\right].
\end{equation}
Compactness alone allows a constant representation. We therefore
apply SIGReg to the distribution of projected ordinary image latents,
\begin{equation}
	\mathcal{L}_{\mathrm{SIGReg}}(\theta)
	=\mathbb{E}_{Z\sim\mathcal{D}_x}\!\left[
	\mathrm{SIGReg}\!\left(h_\theta(Z)\right)\right].
	\label{eq:compactness}
\end{equation}

Following the anti-collapse principle
\citep{bardes2021vicreg,balestriero2025lejepa}, these objectives
contract successful outcomes while encouraging variation over the
broader training distribution. Both objectives use unordered images through the frozen encoder.
They require neither actions nor dynamics predictions. Ordinary
frames are not labeled as failures and may include successful states.

\paragraph{Temporal Ordering.}
Goal compactness does not necessarily specify how cost should behave before
successful states are reached. We additionally use trajectories
$\tau=(z_{0:H},a_{0:H-1})$ from training episodes that contain
goal examples at the end. In addition, rolling out the frozen predictor under the provided
actions generates latents $\hat z_{1:H}$, with $\hat z_0=z_0$.

For trajectory- and dynamics-based losses, we use the cost function $C_{\mathrm{goal}}$ itself as the learning signal. 
First normalize it by its median value on ordinary states:
\begin{equation}
	\widetilde C_{\mathrm{goal}}(z)
	=
	\frac{C_{\mathrm{goal}}(z)}
	{\max\left(
		\operatorname{median}_{u\sim\mathcal D_x}
		C_{\mathrm{goal}}(u),\,\epsilon
		\right)},
	\qquad \epsilon>0.
	\label{eq:normalized-cost}
\end{equation}
The goal center and normalization factor are treated as constants
when differentiating the trajectory-based losses. Let $\mathcal P$ contain temporal pairs $(i,j)$ with $i<j$. For a distance margin $m_t>0$ and $[u]_+=\max(0,u)$, we encourage later
states in a trajectory to get lower cost:
\begin{equation}
	\mathcal L_{\mathrm{time}}
	=
	\mathbb E_{\tau}
	\sum_{(i,j)\in\mathcal P}
	\Big(
	[m_t+\widetilde C_{\mathrm{goal}}(z_j)
	-\widetilde C_{\mathrm{goal}}(z_i)]_+
	+\;[m_t+\widetilde C_{\mathrm{goal}}(\hat z_j)
	-\widetilde C_{\mathrm{goal}}(\hat z_i)]_+
	\Big).
	\label{eq:temporal-loss}
\end{equation}
The first term considers the actual observed temporal order. The second additionally
constrains the dynamics predictions scored during planning.
This ordering is a progress assumption about recorded behavior,
rather than a guarantee of progress. Therefore, data quality is important.

\paragraph{Action-preference Ordering.}
Planning evaluates the quality difference between different action sequences from the
same state. For each given trajectory, we construct $K$ alternative action sequences
$\tilde a_{0:H-1}^{(k)}$ and roll them out from $z_0$.
Let $\hat z_H^{\mathrm{demo}}$ be the predicted endpoint under
the real action sequence and $\hat z_H^{(k)}$ the endpoint under
alternative $k$. For a distance margin $m_p>0$, we encourage a lower cost for the real action sequence
\begin{equation}
	\mathcal L_{\mathrm{pref}}
	=
	\mathbb E_{\tau,\tilde a^{(1:K)}}
	\frac{1}{K}\sum_{k=1}^{K}
	[m_p+\widetilde C_{\mathrm{goal}}(\hat z_H^{\mathrm{demo}})
	-\widetilde C_{\mathrm{goal}}(\hat z_H^{(k)})]_+.
	\label{eq:preference-loss}
\end{equation}
Alternatives are action sequences sampled from other training clips
or noise-perturbed versions of the actual sequence. The loss assumes that real action sequences are preferable to these alternatives and the loss does not require externally
annotated preferences or verified failure labels.

\paragraph{Combined objective.}
Together, the projector parameters $\theta$ are optimized as
\begin{equation}
	\mathcal L_{\mathrm{goal}}
	={}
	\underbrace{
		\mathcal L_{\mathrm{compact}}
		+\lambda\mathcal L_{\mathrm{SIGReg}}
	}_{\text{image-based}}
	+
	\underbrace{
		\lambda_{\mathrm{time}}\mathcal L_{\mathrm{time}}
		+\lambda_{\mathrm{pref}}\mathcal L_{\mathrm{pref}}
	}_{\text{trajectory- and dynamics-based}}.
	\label{eq:goal-loss}
\end{equation}
Setting $\lambda_{\mathrm{time}}=\lambda_{\mathrm{pref}}=0$
recovers projector training from unordered images alone. After training, we compute $y_g$ over the given goal
set. The frozen \LeWM{} planner rolls candidate actions forward
in its native latent space and evaluates predictions using
Eq.~\ref{eq:goal-center-cost}. Inference still requires only the projector network
and one goal center $y_g$.

\subsection{Planning and comparison costs}

Starting from $z_t = f_\phi(x_t)$, \LeWM{} autoregressively predicts the final
latent for each candidate action sequence. Every trajectory remains in the native
latent space, and only its prediction $\hat z_H$ is mapped to goal
space for scoring. We optimize the cost from 
Eq.~\ref{eq:goal-center-cost} with the Cross-Entropy Method (CEM)
\citep{rubinstein2004cross} inside the original \LeWM{} latent MPC pipeline.
All goal representations share the same frozen model, episode starts,
solver settings, and random seeds. The details are reported in Appendix~\ref{app:lewm-details}.
We compare the learned projector with four cost alternatives:
\begin{enumerate}
	\item \textbf{Vanilla \LeWM{}} uses the native cost
	$C_{\mathrm{LeWM}}$ from Eq.~\ref{eq:lewm-cost} and the goal image $x_g$
	supplied by each evaluation episode, like in the original \LeWM{} paper.
	This image is a concrete successful future observation and therefore a
	goal $s \in \goalset$.
	\item \textbf{Latent $k$-NN} has access to the complete goal dataset
	$\mathcal{D}_g$. For cost evaluation, let
	$\mathcal{N}_k(z)\subset\mathcal{D}_g$ be the set of its $k$ closest goal
	latents in Euclidean distance. We average these neighbors into a local
	latent center and measure the distance to it as
	\begin{equation}
		\mu_k(z)=\frac{1}{k}\sum_{z^+\in\mathcal{N}_k(z)}z^+,
		\qquad
		C_{k\mathrm{NN}}(z)=\frac{1}{d_z}\lVert z-\mu_k(z)\rVert_2^2.
		\label{eq:knn}
	\end{equation}
	We evaluate $k\in\{1,3,5\}$. For $k=1$, the cost is just the minimum MSE to any latent goal.
	\item \textbf{Latent mean} also uses $D_g$ and computes the center over all goal latents directly
	\begin{equation}
		\bar z_g=\mathbb{E}_{\mathcal{D}_g}[z^+], \quad \quad
		C_{\mathrm{z-mean}}(z)=\frac{1}{d_z}\lVert z-\bar z_g\rVert_2^2.
	\end{equation}
	This cost method checks whether averaging in latent and goal space makes a difference.
	
	\item \textbf{Random projector} evaluates an untrained goal projector. Cost follows Equation~\ref{eq:goal-center-cost}.
\end{enumerate}

\section{Evaluation}
\label{sec:evaluation}

We use three continuous-control datasets from the original \LeWM{} study\footnote{The
	official datasets are available at {\tiny
		\url{https://huggingface.co/collections/quentinll/lewm}}.}. Figure~\ref{fig:start-images}
shows representative evaluation starts, while Figure~\ref{fig:goal-images}
shows some goal images. Simulator information is only used to identify goal images and their respective episodes and later for measuring success during evaluation. Planning still uses RGB images only. The following success criteria apply to every method:

\textbf{Push-T.}
The goal is to cover the green T-shaped target with the movable gray
T-shaped object. Goal images are training frames with at most 100
visible green pixels, yielding approximately 1,500 images/episodes. An evaluation
succeeds when the object position error is below 20 pixels and the circular
angle error is below $\pi/9$ (20 degrees). These thresholds are taken from the original
\LeWM{} eval, but success now no longer depends on the agent's final position which is simply ignored.

\textbf{Two-Room.}
The goal is to enter the left room. A frame is considered a goal image when the
agent's horizontal coordinate satisfies $x<112$. We sample 1,000 diverse goal
frames. An evaluation succeeds at any position with $x<112$ after starting in
the right room, where $x\geq112$ and $y$ coordinate is arbitrary.

\textbf{OGBench-Cube.}
The goal is to pick up the red cube. A goal image requires object height
above 0.06\,m, gripper contact above 0.5, and object--end-effector distance below
0.06\,m. We use 1,000 goal frames that vary in object and robot-arm position,
while all images are showing the red cube lifted above the ground. Evaluation succeeds when the same height and distance thresholds are met and a relaxed contact threshold of 0.1 is reached. However,  all three conditions need to hold for fifteen consecutive environment steps (or three from the perspective of LeWM).

\subsection{Training and evaluation protocol}

For every dataset, we train three \LeWM{} models with different seeds and learn a linear and MLP projector for each model. At first, the linear model only uses compactness and SIGReg loss to demonstrate the performance when no dynamics information is available. Ablations will introduce the dynamics loss for it later again. Each projector network has a dataset-specific
hyperparameter configuration which is shared over all seeds. Appendix~\ref{app:lewm-details} lists these settings and Appendix~\ref{app:details} compares our \LeWM{} models to the original paper results. In addition, we tune the projector's hyperparameters on 50 training episodes (these trajectories are part of the projector's training data) per dataset that are distinct from the evaluation episodes. All reported planning runs use the same evaluation episodes (not in the projector's dataset, but previously used for \LeWM{} training) and are exactly paired across methods. They have the same start positions, goal offsets, action budget, and CEM randomness. 
We select start positions algorithmically as good as possible to get diverse positions and orientations, as shown in Figure~\ref{fig:start-images}, while no start satisfies the goal conditions in advance.

Push-T uses 200 diverse starts selected by block position, block angle and agent location. Two-Room uses 100  right-room locations whose paired future enters the left room. OGB-Cube uses 100 different starts with a resting object (height at most 0.03\,m and contact below 0.1), 
and initial gripper to object distance at most 0.10\,m. We average successes across
the three seeds and report standard deviation. 

\section{Experiments}
\label{sec:results}

\begin{figure}[t]
	\centering
	\includegraphics[width=\linewidth]{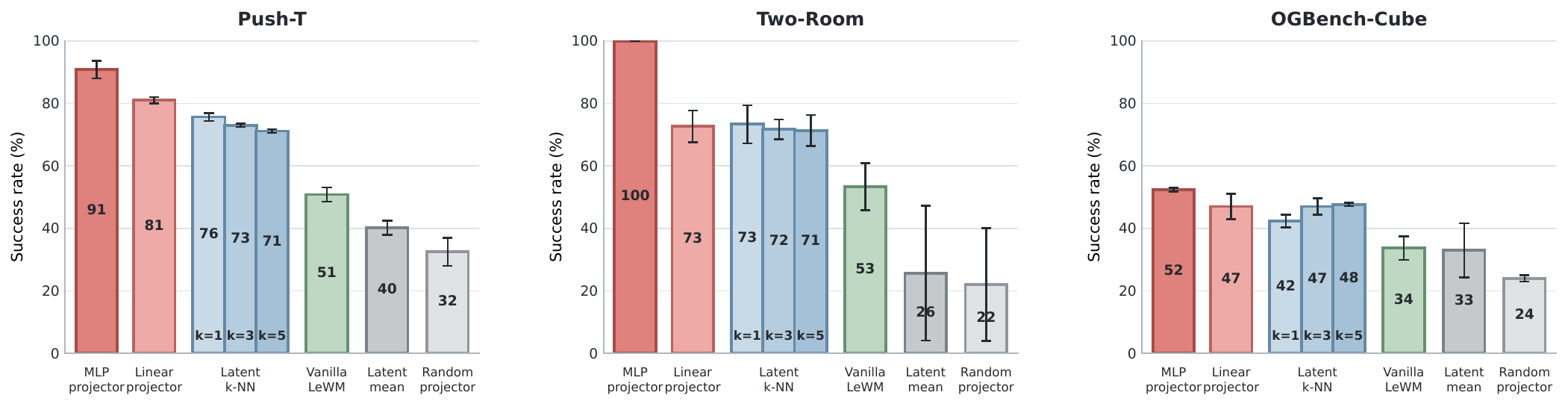}
	\caption{\textbf{Goal Success Rates.} Success rates averaged
		over three seeds with standard deviation intervals. All methods utilize the goal-set for cost estimation except Vanilla \LeWM{} that uses the particular
		goal image given by the evaluation episode (as in the original paper). In this figure, the linear projector uses only compactness and SIGReg loss.}
	\label{fig:success}
\end{figure}

Figure~\ref{fig:success} presents the main comparison. At first, it shows
that the learned projectors do more than averaging goal latents and the transformation to a learned goal space is genuinely useful. The latent mean cost reaches 40.2\%, 25.7\%, and 33.0\% on Push-T, Two-Room, and OGB-Cube, while an untrained projector reaches 32.5\%, 22.0\%,
\begin{wrapfigure}{r}{0.23\textwidth}
	\centering
	\includegraphics[width=0.16\textwidth]{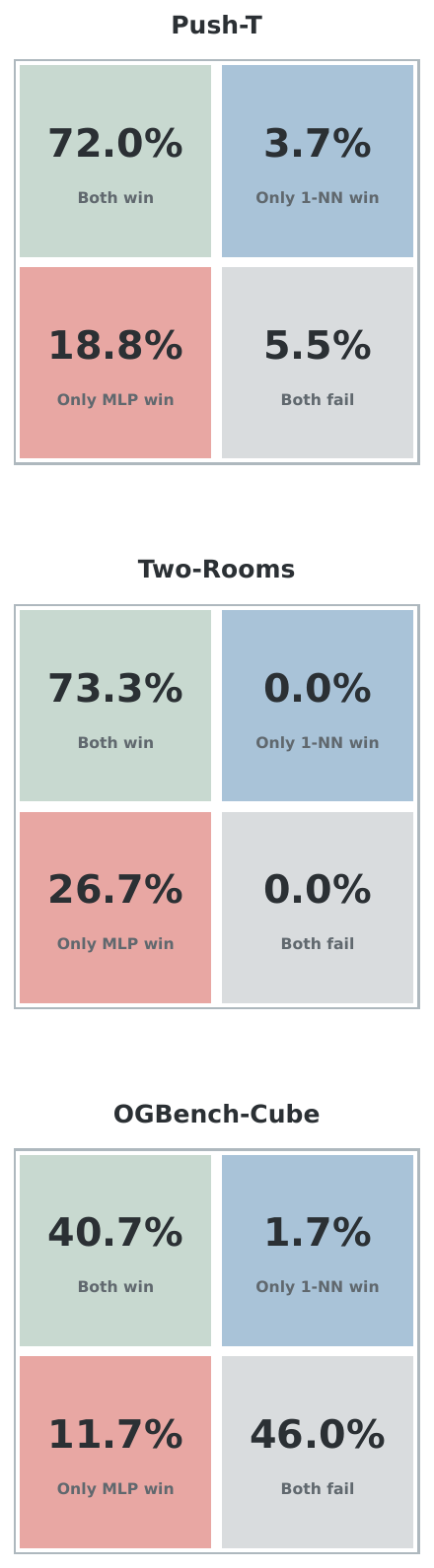}
	\caption{\textbf{MLP vs. 1-NN.} Overlapping and non-overlapping success rates.}
	\label{fig:paired_comparison}
\end{wrapfigure} 
and 24.0\%. Both trail the trained linear projector at 81.0\%, 72.7\%, and 47.0\% respectively and the difference is even more significant for the MLP variant. The improvement therefore comes from learning dynamics and which latent directions encode task-irrelevant variation, not merely from taking a global mean or using a projection.

Overall, the MLP projector reaches 90.8\%, 100\% and 52.3\% on Push-T, Two-Room, and OGB-Cube, respectively. The increase in success rate for Push-T and Two-Room is noticeable while being slightly better in OGB-Cube. The remaining OGB-Cube failures may reflect limitations in both predictive accuracy of \LeWM{} and the learned cost. Our present experiments do not isolate these factors.

The linear projector still reaches 81.0\%, 72.7\% and 47.0\% success rates. It surpasses all k-NN baselines by at least 5.3 percentage points in Push-T while being tied in performance for Two-Room and OGB-Cube. Push-T is the clearest evidence for the
intended invariance. Training collapses agent positions of the aligned
block into a representation that remains useful for planning. The cost landscape remains intact without additional dynamics losses and operates solely on compactness and SIGReg.

Vanilla image-conditioned \LeWM{} reaches 50.8\% on Push-T, 53.3\% on Two-Room, and 33.7\% on OGB-Cube. These success rates are objectively lower than those reported in the original \LeWM{} evaluation, because our eval has a different specification. First, a goal image is 50 environment steps after the start position rather than 25, because the goal criteria are often not reached after 25 steps. And more importantly, we select only evaluation trajectories whose future observation satisfies the abstract goal. The original evaluation asks the controller to reach a later observation from the same trajectory, without
requiring that this final observation solves a particular abstract goal
\citep{maes2026leworldmodel}. Our protocol is therefore both longer-horizon and
goal-constrained. However, considering the original \LeWM{} eval, our trained models reach very comparable results in their setup. Please see Appendix \ref{app:details} for reproduction details. Under our shared protocol, the learned projector improves on
vanilla \LeWM{} by $+40.0$, $+46.7$, and $+18.6$ percentage points, respectively. Thus,
even though the given image shows a goal state for Vanilla \LeWM{}, reaching that particular image to fulfill the goal requirements is less effective.

\begin{wrapfigure}{r}{0.55\textwidth}
	\centering
	\includegraphics[width=0.54\textwidth]{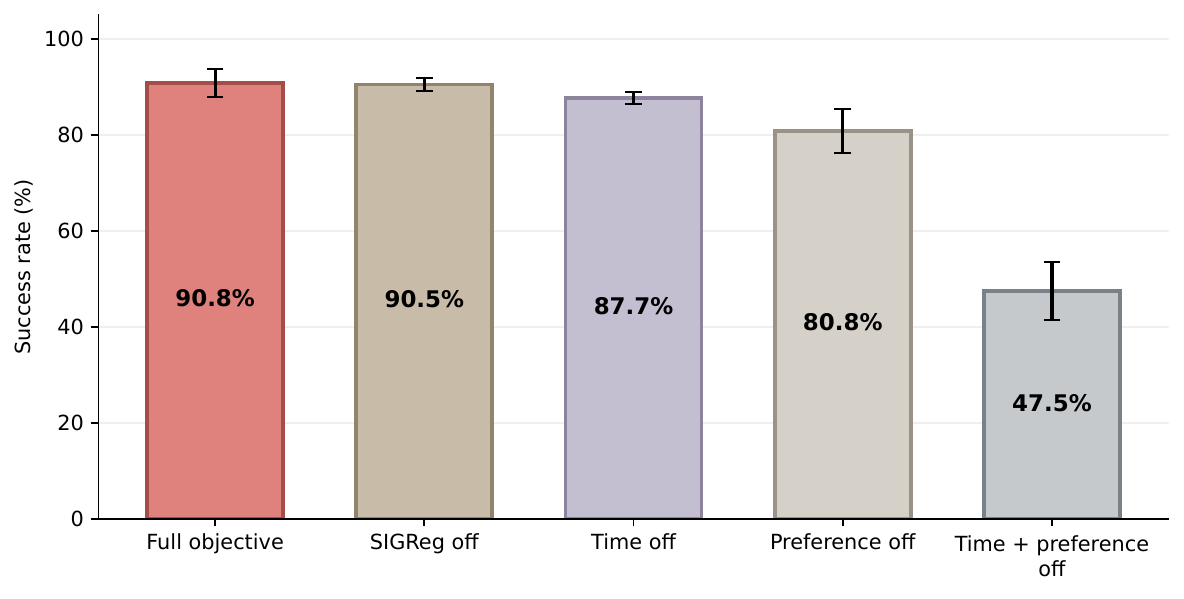}
	\caption{\textbf{Effect of Individual Loss Terms on Push-T Planning Success}. We compare the MLP projector’s full objective with variants that disable SIGReg, temporal ordering, action-preference learning, or both temporal ordering and preference learning. Compactness remains enabled throughout and the eval stays identical.}
	\label{fig:loss_ablation}
\end{wrapfigure}

\section{Further Ablations and Analysis}

\begin{figure}[t]
	\centering
	
	\begin{subfigure}[t]{0.48\textwidth}
		\centering
		\includegraphics[width=\linewidth]{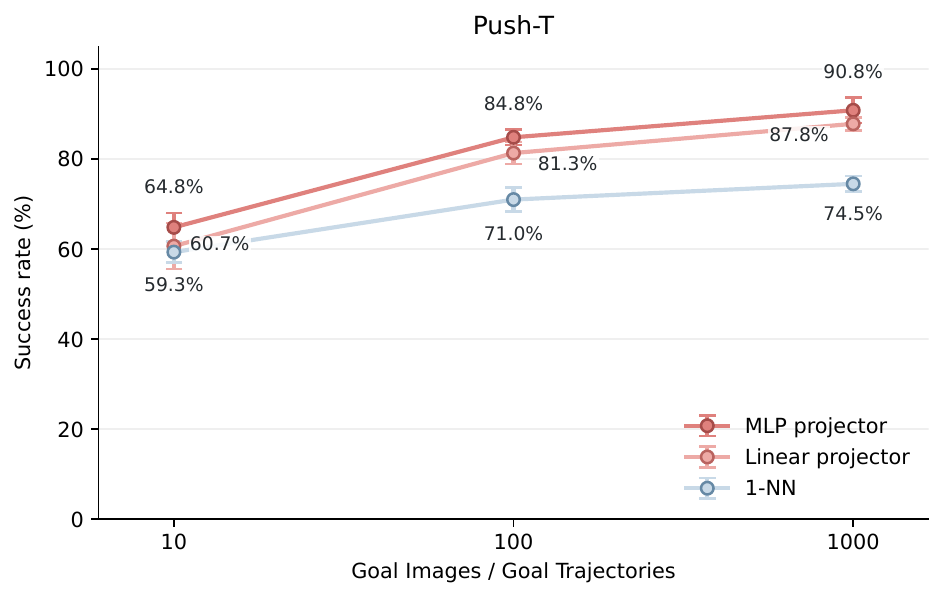}
		\label{fig:first}
	\end{subfigure}
	\hfill
	\begin{subfigure}[t]{0.48\textwidth}
		\centering
		\includegraphics[width=\linewidth]{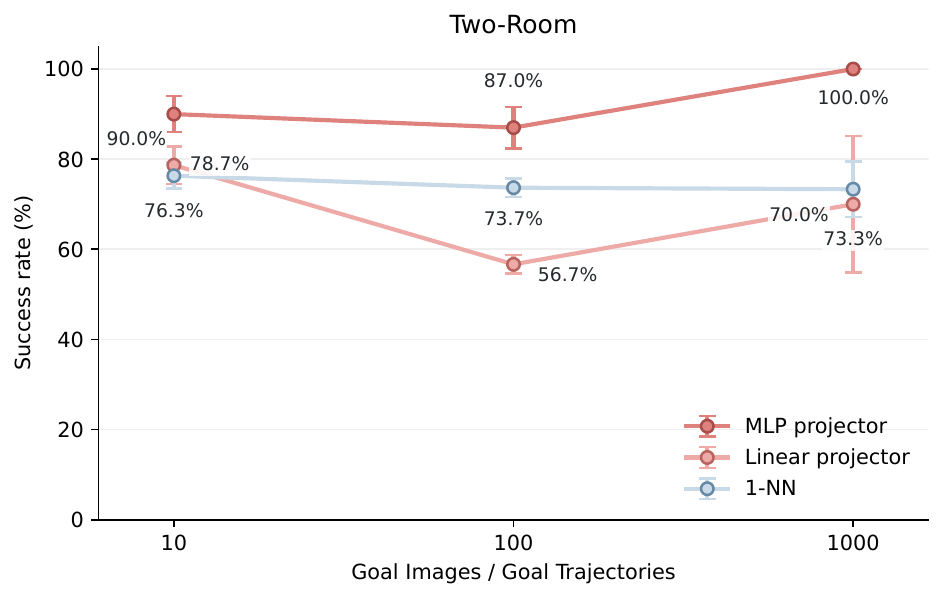}
		\label{fig:second}
	\end{subfigure}
	
	\caption{\textbf{Effect of Goal-data Budget on Planning Success in Push-T (left) and Two-Room (right).} We vary the number of goal images / trajectories available to each training run. The MLP and the linear projector use the full objective. Points show mean success rates across three world-model seeds, with error bars indicating standard deviation.}
	\label{fig:both}
\end{figure}

\paragraph{Paired Outcomes.}The bar chart in Figure \ref{fig:success} can hide whether two costs solve the same episodes. Therefore, Figure~\ref{fig:paired_comparison} compares paired binary outcomes between 1-NN and the MLP projector. On Push-T, 72.0\% of episodes are solved by both methods, 18.8\% only by the projector, 3.7\% only by 1-NN, and 5.5\% by neither. Also, Two-Room shows a noticeable advantage while OGB-Cube is slightly better.

\paragraph{Ablations on Loss Terms.}
Further, Figure~\ref{fig:loss_ablation} characterizes the loss objective benefits. It indicates that action-preference learning makes the largest contribution among the individual auxiliary losses. Removing it reduces mean success from 90.8\% to 80.8\%, whereas removing temporal ordering results in a smaller decrease to 87.7\%. 
Removing SIGReg has little effect on mean Push-T success under the full objective, suggesting that the trajectory-based losses provide sufficient structure in this setting. In contrast, removing both trajectory losses reduces success to 47.5\%.
Although, Figure~\ref{fig:success} shows that linear projectors work with only compactness and SIGReg.

\paragraph{Covariance Ablation.}
To test whether SIGReg provides benefits beyond preserving second-order variation, we replace it with a closed-form covariance constraint for the linear projector:
\begin{equation}
	\min_W \operatorname{tr}(W\Sigma_g W^\top)
	\quad\mathrm{s.t.}\quad
	W(\Sigma_x+\lambda_{\mathrm{ridge}}I)W^\top=I,
\end{equation}
whose solution uses the $d_g$ smallest eigenvectors of
$\Sigma_g v=\gamma(\Sigma_x+\lambda_{\mathrm{ridge}}I)v$.
Sweeping across the three world-model seeds results in
$\lambda_{\mathrm{ridge}}=10^{-4}$. This covariance-only variant reaches 71.3\%~$\pm 4.73$ on Push-T, compared with
81.0\% for SIGReg, indicating that second-order preservation alone
does not recover the same representation as hypothesized by \cite{balestriero2025lejepa}.

\begin{wrapfigure}{r}{0.55\textwidth}
	\centering
	\includegraphics[width=0.54\textwidth]{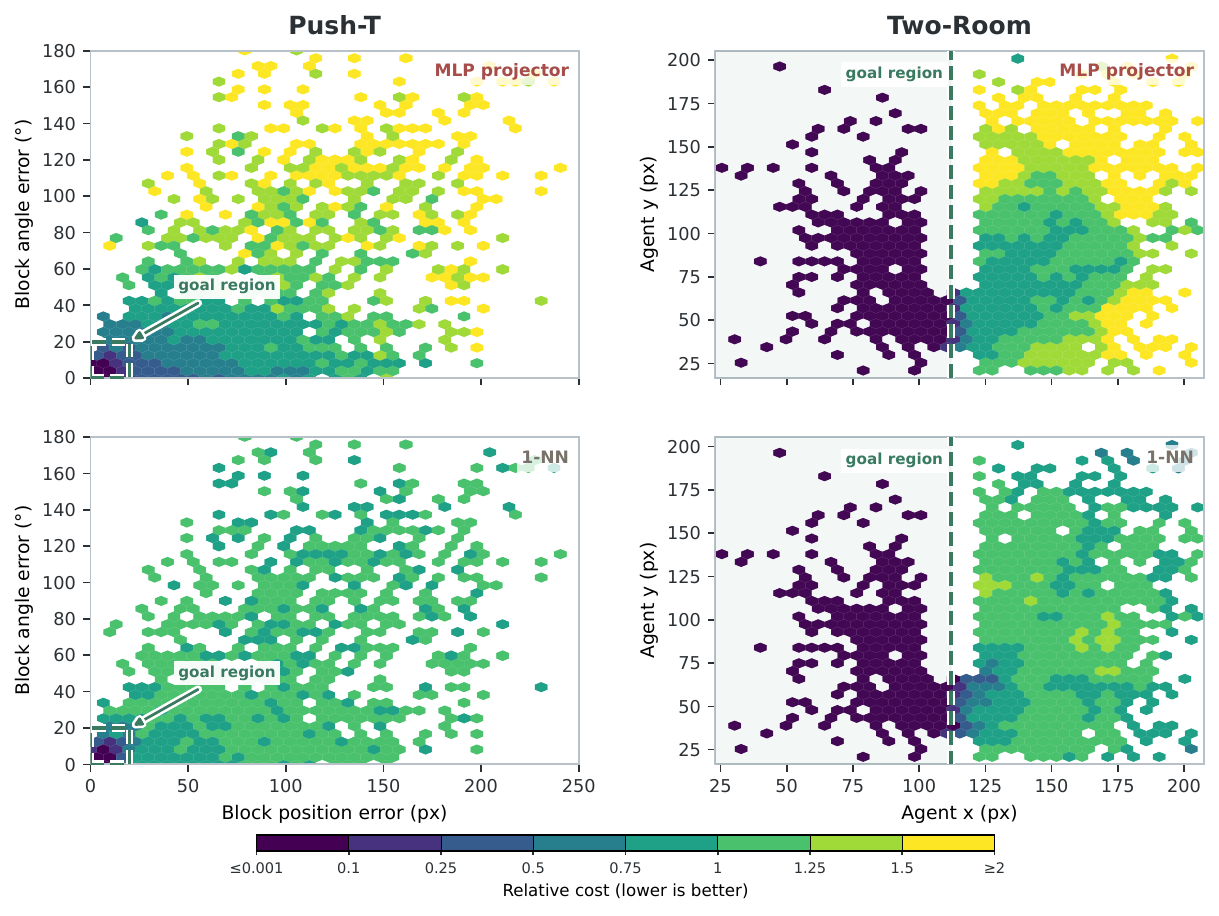}
	\caption{\textbf{Cost Landscapes for Push-T (left) and Two-Room (right)}. Hexagons show median costs, normalized by each method’s median non-goal cost. Discrete color bands indicate increasing relative cost, while dashed boundaries mark the goal region. The MLP shows a more smooth decrease in cost.}
	\label{fig:landscape}
\end{wrapfigure}

\begin{figure}[t]
	\centering
	\includegraphics[width=115mm]{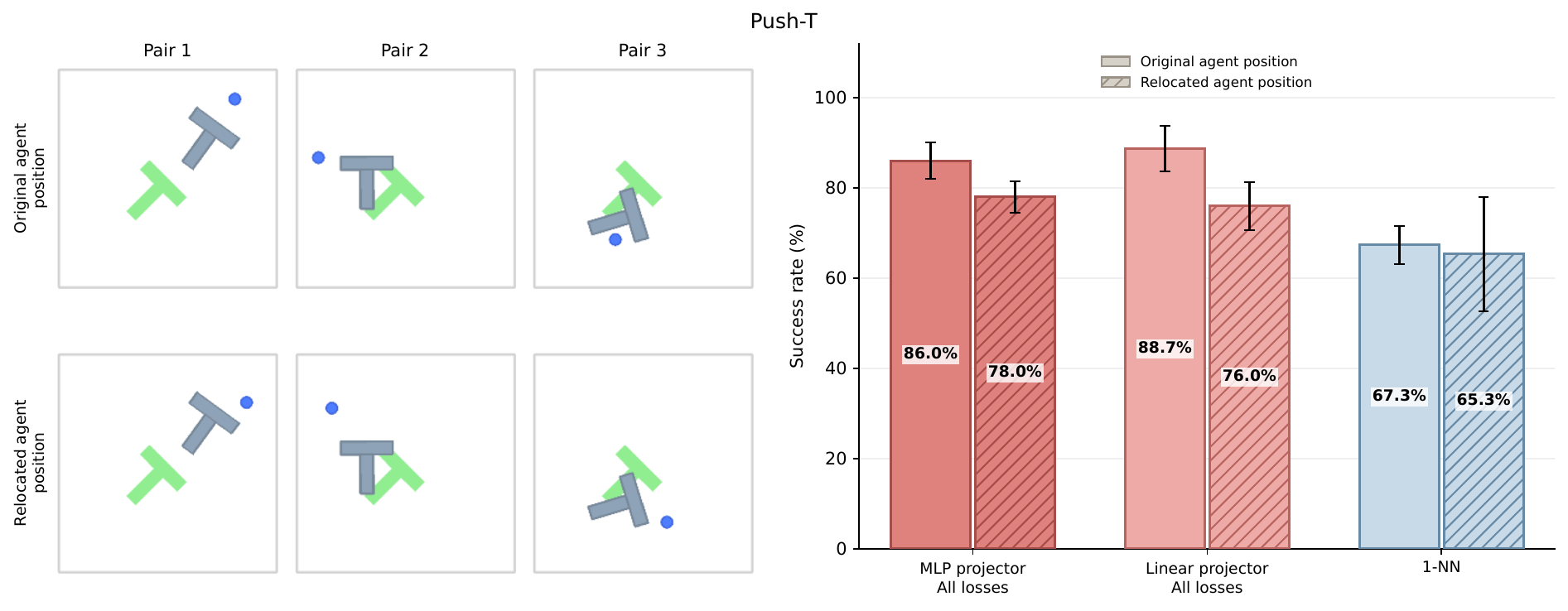}
	\caption{\textbf{Robustness to Agent-position Interventions in Push-T.} Left: three example pairs with original (top) and relocated (bottom) agent positions. Right: success rates for 1-NN and linear and MLP projectors trained with the full objective. Bars show means across three world-model seeds. Each seed is evaluated on 50 pairs.}
	\label{fig:ablation_invariance_position}
\end{figure}

\paragraph{Robustness to Agent-Position Interventions.} To evaluate robustness to agent-position changes, we directly modify the Push-T simulator to construct 50 paired initial states, preserving the block pose, goal configuration, and agent-to-block distance while resetting velocities to zero. Figure~\ref{fig:ablation_invariance_position} shows three example pairs and planning success across three world-model seeds. Relocation reduces success from 86.0\% to 78.0\% for the full-objective MLP and from 88.7\% to 76.0\% for the full-objective linear projector. Although the MLP shows a smaller decrease, the difference is modest. The 1-NN baseline changes less (67.3\% to 65.3\%) but performs worse in both conditions. These results support robustness under the tested relocations, while acknowledging that agent position can affect control difficulty even when the goal-relevant object configuration remains unchanged.

\paragraph{Planning-cost Landscape.}
Figure~\ref{fig:landscape} compares normalized MLP and 1-NN costs over task-relevant state coordinates. Both assign low costs within the goal region, while the MLP shows a more pronounced increase farther from it. This suggests stronger task-relevant structure in the learned representation.

\section{Conclusion}
\label{sec:conclusion}

We extended \LeWM{} to plan toward sets of successful outcomes by learning a
goal-specific projector while keeping the encoder and dynamics frozen. Across
three environments and three world-model seeds, the full-objective MLP goal projector
surpasses single-goal-image and latent k-NN planning under a shared protocol.
Push-T ablations highlight the importance of trajectory-based objective functions for
learning useful planning costs. These results support separating predictive
representations from task-specific goal metrics. This opens a path toward
reusing a single world model across diverse tasks, each defined by examples
of what success can look like.

\subsection*{AI use statement}

In this work, we used generative AI tools for aid and polish writing, for retrieval and discovery, for research execution (implement methods) and to draft sections of the paper. 

We have not used generative AI tools for generating synthetic datasets, help develop theoretical models or conceptual frameworks, formulate mathematical claims, provide critical ingredients for proving mathematical claims, assist in the writing of proofs, propose or refine hypotheses, design or provide feedback on research  methodology or experiments,  assist with translation, clean and reformat dataset, support qualitative and thematic data analysis or interpret results. 

Additionally, we used generative AI tools for some figure generation. We have reviewed all AI-assisted work. We checked LLM-generated figures for their correct data usage. LLM-generated code was verified and tested (with LLM-generated tests) for correctness by 1 author. Human-generated research ideas were executed by LLM agents. We take responsibility for the final content of this work, including text, claims or artifacts produced with the aid of generative AI.

\bibliography{iclr2027_conference}

@article{ha2018world,
  title={World models},
  author={Ha, David and Schmidhuber, J{\"u}rgen},
  journal={arXiv preprint arXiv:1803.10122},
  volume={2},
  number={3},
  pages={440},
  year={2018}
}

@article{hafner2023mastering,
  title={Mastering diverse domains through world models},
  author={Hafner, Danijar and Pasukonis, Jurgis and Ba, Jimmy and Lillicrap, Timothy},
  journal={arXiv preprint arXiv:2301.04104},
  year={2023}
}

@article{robine2023transformer,
  title={Transformer-based world models are happy with 100k interactions},
  author={Robine, Jan and H{\"o}ftmann, Marc and Uelwer, Tobias and Harmeling, Stefan},
  journal={arXiv preprint arXiv:2303.07109},
  year={2023}
}

@article{maes2026leworldmodel,
  title={Leworldmodel: Stable end-to-end joint-embedding predictive architecture from pixels},
  author={Maes, Lucas and Lidec, Quentin Le and Scieur, Damien and LeCun, Yann and Balestriero, Randall},
  journal={arXiv preprint arXiv:2603.19312},
  year={2026}
}

@inproceedings{schaul2015universal,
  title={Universal value function approximators},
  author={Schaul, Tom and Horgan, Daniel and Gregor, Karol and Silver, David},
  booktitle={International conference on machine learning},
  pages={1312--1320},
  year={2015},
  organization={PMLR}
}

@article{andrychowicz2017hindsight,
  title={Hindsight experience replay},
  author={Andrychowicz, Marcin and Wolski, Filip and Ray, Alex and Schneider, Jonas and Fong, Rachel and Welinder, Peter and McGrew, Bob and Tobin, Josh and Pieter Abbeel, OpenAI and Zaremba, Wojciech},
  journal={Advances in neural information processing systems},
  volume={30},
  year={2017}
}

@article{nasiriany2019planning,
  title={Planning with goal-conditioned policies},
  author={Nasiriany, Soroush and Pong, Vitchyr and Lin, Steven and Levine, Sergey},
  journal={Advances in neural information processing systems},
  volume={32},
  year={2019}
}

@book{rubinstein2004cross,
  title={The cross-entropy method: a unified approach to combinatorial optimization, Monte-Carlo simulation, and machine learning},
  author={Rubinstein, Reuven Y and Kroese, Dirk P},
  volume={133},
  year={2004},
  publisher={Springer}
}

@article{dosovitskiy2020image,
  title={An image is worth 16x16 words: Transformers for image recognition at scale},
  author={Dosovitskiy, Alexey and Beyer, Lucas and Kolesnikov, Alexander and Weissenborn, Dirk and Zhai, Xiaohua and Unterthiner, Thomas and Dehghani, Mostafa and Minderer, Matthias and Heigold, Georg and Gelly, Sylvain and others},
  journal={arXiv preprint arXiv:2010.11929},
  year={2020}
}

@article{mcinnes2018umap,
  title={Umap: Uniform manifold approximation and projection for dimension reduction},
  author={McInnes, Leland and Healy, John and Melville, James},
  journal={arXiv preprint arXiv:1802.03426},
  year={2018}
}

@article{bardes2021vicreg,
  title={Vicreg: Variance-invariance-covariance regularization for self-supervised learning},
  author={Bardes, Adrien and Ponce, Jean and LeCun, Yann},
  journal={arXiv preprint arXiv:2105.04906},
  year={2021}
}

@article{balestriero2025lejepa,
  title={Lejepa: Provable and scalable self-supervised learning without the heuristics},
  author={Balestriero, Randall and LeCun, Yann},
  journal={arXiv preprint arXiv:2511.08544},
  year={2025}
}

@inproceedings{finn2017deep,
  title={Deep visual foresight for planning robot motion},
  author={Finn, Chelsea and Levine, Sergey},
  booktitle={2017 IEEE international conference on robotics and automation (ICRA)},
  pages={2786--2793},
  year={2017},
  organization={IEEE}
}

@inproceedings{hafner2019learning,
  title={Learning latent dynamics for planning from pixels},
  author={Hafner, Danijar and Lillicrap, Timothy and Fischer, Ian and Villegas, Ruben and Ha, David and Lee, Honglak and Davidson, James},
  booktitle={International conference on machine learning},
  pages={2555--2565},
  year={2019},
  organization={PMLR}
}

@inproceedings{srinivas2018universal,
  title={Universal planning networks: Learning generalizable representations for visuomotor control},
  author={Srinivas, Aravind and Jabri, Allan and Abbeel, Pieter and Levine, Sergey and Finn, Chelsea},
  booktitle={International conference on machine learning},
  pages={4732--4741},
  year={2018},
  organization={PMLR}
}

@article{tian2020model,
  title={Model-based visual planning with self-supervised functional distances},
  author={Tian, Stephen and Nair, Suraj and Ebert, Frederik and Dasari, Sudeep and Eysenbach, Benjamin and Finn, Chelsea and Levine, Sergey},
  journal={arXiv preprint arXiv:2012.15373},
  year={2020}
}

@inproceedings{nair2020goal,
  title={Goal-aware prediction: Learning to model what matters},
  author={Nair, Suraj and Savarese, Silvio and Finn, Chelsea},
  booktitle={International conference on machine learning},
  pages={7207--7219},
  year={2020},
  organization={PMLR}
}

@inproceedings{hansen2022bisimulation,
  title={Bisimulation makes analogies in goal-conditioned reinforcement learning},
  author={Hansen-Estruch, Philippe and Zhang, Amy and Nair, Ashvin and Yin, Patrick and Levine, Sergey},
  booktitle={International Conference on Machine Learning},
  pages={8407--8426},
  year={2022},
  organization={PMLR}
}

@article{conkey2020planning,
  title={Planning under uncertainty to goal distributions},
  author={Conkey, Adam and Hermans, Tucker},
  journal={arXiv preprint arXiv:2011.04782},
  year={2020}
}

@inproceedings{nasiriany2021disco,
  title={Disco rl: Distribution-conditioned reinforcement learning for general-purpose policies},
  author={Nasiriany, Soroush and Pong, Vitchyr H and Nair, Ashvin and Khazatsky, Alexander and Berseth, Glen and Levine, Sergey},
  booktitle={2021 IEEE International Conference on Robotics and Automation (ICRA)},
  pages={6635--6641},
  year={2021},
  organization={IEEE}
}

@inproceedings{pavlasek2023ready,
  title={Ready, set, plan! planning to goal sets using generalized bayesian inference},
  author={Pavlasek, Jana and Lewis, Stanley Robert and Sundaralingam, Balakumar and Ramos, Fabio and Hermans, Tucker},
  booktitle={7th Annual Conference on Robot Learning},
  year={2023}
}

@article{eysenbach2021replacing,
  title={Replacing rewards with examples: Example-based policy search via recursive classification},
  author={Eysenbach, Ben and Levine, Sergey and Salakhutdinov, Russ R},
  journal={Advances in Neural Information Processing Systems},
  volume={34},
  pages={11541--11552},
  year={2021}
}

@article{bar2005learning,
  title={Learning a Mahalanobis metric from equivalence constraints.},
  author={Bar-Hillel, Aharon and Hertz, Tomer and Shental, Noam and Weinshall, Daphna and Ridgeway, Greg},
  journal={Journal of machine learning research},
  volume={6},
  number={6},
  pages={937},
  year={2005}
}

@article{globerson2005metric,
  title={Metric learning by collapsing classes},
  author={Globerson, Amir and Roweis, Sam},
  journal={Advances in neural information processing systems},
  volume={18},
  year={2005}
}

@inproceedings{xie2018few,
  title={Few-shot goal inference for visuomotor learning and planning},
  author={Xie, Annie and Singh, Avi and Levine, Sergey and Finn, Chelsea},
  booktitle={Conference on Robot Learning},
  pages={40--52},
  year={2018},
  organization={PMLR}
}

@article{micheli2022transformers,
  title={Transformers are sample-efficient world models},
  author={Micheli, Vincent and Alonso, Eloi and Fleuret, Fran{\c{c}}ois},
  journal={arXiv preprint arXiv:2209.00588},
  year={2022}
}
\bibliographystyle{iclr2027_conference}

\newpage
\appendix

\section{LeWM and Planning Implementation Details}
\label{app:lewm-details}

\paragraph{Original \LeWM{} Backbone.}
We rebuild the \LeWM{} implementation used in the original paper
\citep{maes2026leworldmodel}. Observations are resized to $224\times224$ pixels
and encoded by a 12-layer ViT with patch size 14, three attention heads, and
hidden width 192~\citep{dosovitskiy2020image}. A linear BatchNorm projection
maps the encoder's class token to the $d_z=384$ latent used by the loss and
planner. The action-conditioned predictor has six Transformer layers, 16
attention heads, and 10\% MLP dropout. It is trained jointly with the encoder
using next-latent mean-squared error and SIGReg ($\lambda=0.1$), exactly as in \LeWM{}. Our
goal-set experiments freeze this complete model. No encoder,
predictor, or world-model training objective is changed. For each environment,
we use three independently trained world-model checkpoints.

\paragraph{Linear Projector without Dynamics Losses.} The linear projector
output dimension $d_g$ is 256 for Push-T and 128 for Two-Room and OGBench-Cube,
also summarized in Table~\ref{tab:projector-config}. SIGReg uses 1,024 random
unit directions and averages their Epps--Pulley statistics. Goal and ordinary
frames are sampled independently, and the loss $\mathcal{L}_{\mathrm{compact}}$ uses the empirical
mean of the current goal minibatch. We optimize the projector with AdamW using
batches of 48 ordinary frames and 48 goal frames, a learning rate of
$5\times10^{-5}$ with cosine decay, weight decay 0.01, and
$\beta=(0.9,0.95)$. The goal set $D_g$ contains $N_g$ images and after training, the goal center $y_g$ is computed once over the complete goal dataset $D_g$.

\begin{table}[h]
	\caption{\textbf{Linear Goal-projector Configurations without Dynamics Losses}. Each row is fixed across all seeds.}
	\label{tab:projector-config}
	\centering
	\small
	\begin{tabular}{lrrrr}
		\toprule
		Dataset & $d_g$ & Steps & $N_g$ & SIGReg $\lambda$ \\
		\midrule
		Push-T & 256 & 4,000 & 1,000 & 0.015 \\
		Two-Room & 128 & 1,000 & 1,000 & 0.14 \\
		OGBench-Cube & 128 & 1,500 & 1,000 & 0.05 \\
		\bottomrule
	\end{tabular}
\end{table}

\paragraph{Goal Projectors with Full Objective.} 
We implement $h_\theta$ as a linear or as a three-layer MLP with dimensions
$384 \rightarrow 512 \rightarrow 512 \rightarrow 256$.
The two hidden layers use $\tanh$ activations. All layers use biases, and we use neither
normalization layers nor dropout. The projector is randomly
initialized, while the LeWM encoder and predictor remain frozen.

Each update samples independently, 48 ordinary
frames, 48 goal frames, and 48 trajectory clips. Clips are short windows within a goal trajectory and are sampled randomly. We train for
5,000 updates using AdamW with learning rate $5\times10^{-5}$,
cosine decay, weight decay $0.01$, and
$\beta=(0.9,0.95)$.
After training, the goal center is recomputed as the mean
projected representation of the complete selected goal set.

\begin{table}[h]
	\centering
	\caption{\textbf{Projector Training Configurations}.
		All environments use the same architecture, output dimension
		$d_g=256$, and 5,000 optimization updates.
		Each configuration is fixed across the three world-model seeds.}
	\label{tab:mlp-projector-config}
	\small
	\begin{tabular}{lccc}
		\toprule
		Dataset
		& $\lambda_{\mathrm{SIGReg}}$
		& $\lambda_{\mathrm{time}}$
		& $\lambda_{\mathrm{pref}}$ \\
		\midrule
		Push-T       & $0.015$ & $1$      & $1$      \\
		Two-Room     & $0.015$ & $10^{-2}$ & $10^{-2}$ \\
		OGBench-Cube & $0.015$ & $10^{-4}$ & $10^{-4}$ \\
		\bottomrule
	\end{tabular}
\end{table}

The training objective is
\begin{equation}
	\mathcal{L}
	=
	\mathcal{L}_{\mathrm{compact}}
	+
	\lambda_{\mathrm{SIGReg}}\mathcal{L}_{\mathrm{SIGReg}}
	+
	\lambda_{\mathrm{time}}
	\left(
	\mathcal{L}_{\mathrm{time}}^{\mathrm{obs}}
	+
	\mathcal{L}_{\mathrm{time}}^{\mathrm{pred}}
	\right)
	+
	\lambda_{\mathrm{pref}}\mathcal{L}_{\mathrm{pref}}.
\end{equation}
Temporal ordering is applied to both observed and predicted
six-state clips spanning five latent transitions.
We compare state-index pairs
$\{(0,3),(0,4),(0,5),(1,4),(1,5),(2,5)\}$,
encouraging later states to have lower cost with a distance
margin of $0.05$.
The action-preference loss uses the same margin to favor the predicted
endpoint of the demonstrated action sequence over four
alternatives rolled out from the same initial latent. Specifically,
two action sequences are randomly sampled from the training dataset
and two noisy versions of the demonstrated sequence are generated.
Gaussian perturbations use standard deviations $0.5$ and $1.0$
in normalized action space.

For both auxiliary losses, costs are measured relative to the
current goal-minibatch center and divided by the median
ordinary-minibatch cost, clamped below at $10^{-4}$.
The center and normalization factor are detached from the
gradient computation. Table~\ref{tab:mlp-projector-config}
reports the environment-specific loss weights.

\paragraph{Latent Planning.}
We keep the original \LeWM{} CEM-based MPC pipeline and change only the
cost function. Therefore in every comparison, CEM samples 300 action sequences per
iteration, runs for 30 iterations, and keeps 30 elites. The planning horizon
is five latent transitions. As in \LeWM{}, frame skip groups five primitive
actions into each latent transition. The complete five-block plan is executed
before replanning, so the 50-step evaluation budget allows at most two planning
rounds. All methods use these identical settings, while only the goal
cost listed in Section~\ref{sec:method} differs. Each start is paired with
a qualifying dataset goal 50 primitive steps later, and every controller has a
budget of 50 actions.

\section{Seed-Level Results}
\label{app:seed-results}

\begin{table}[h]
	\caption{Success rate (\%) for every world-model seed. All methods within a
		dataset are evaluated on identical episodes. Vanilla \LeWM{} uses the
		goal image supplied by the episode.}
	\label{tab:seed-results}
	\centering
	\scriptsize
	\begin{tabular}{llrrrrrrrr}
		\toprule
		Dataset & Seed & MLP & Linear & Vanilla & 1-NN & 3-NN & 5-NN & Mean & Random \\
		\midrule
		Push-T & 1 & 94.0 & 82.0 & 53.0 & 74.5 & 73.0 & 71.5 & 40.0 & 28.0 \\
		& 2 & 90.0 & 81.0 & 51.0 & 77.0 & 73.5 & 71.5 & 42.5 & 32.5 \\
		& 3 & 88.5 & 80.0 & 48.5 & 75.5 & 72.5 & 70.5 & 38.0 & 37.0 \\
		\midrule
		Two-Room & 1 & 100.0 & 68.0 & 48.0 & 80.0 & 73.0 & 69.0 & 3.0 & 7.0 \\
		& 2 & 100.0 & 78.0 & 50.0 & 72.0 & 74.0 & 77.0 & 28.0 & 17.0 \\
		& 3 & 100.0 & 72.0 & 62.0 & 68.0 & 68.0 & 68.0 & 46.0 & 42.0 \\
		\midrule
		OGBench-Cube & 1 & 52.0 & 51.0 & 32.0 & 43.0 & 45.0 & 47.0 & 28.0 & 24.0 \\
		& 2 & 52.0 & 47.0 & 31.0 & 40.0 & 46.0 & 48.0 & 43.0 & 23.0 \\
		& 3 & 53.0 & 43.0 & 38.0 & 44.0 & 50.0 & 48.0 & 28.0 & 25.0 \\
		\bottomrule
	\end{tabular}
\end{table}

\section{Additional Reproducibility Details}
\label{app:details}

Table~\ref{tab:lewm_evaluation} presents the reproduction quality of our own \LeWM{} implementation compared to the reported performance of \cite{maes2026leworldmodel}. The table uses the same evaluation protocol that is applied for the original work and shows comparable results.

\begin{table}
	\centering
	\caption{\textbf{\LeWM{} Reproduction.} Success rates (\%) following the original \LeWM{} evaluation protocol. This includes a goal offset of 25, action budget of 50 etc.}
	\label{tab:lewm_evaluation}
	\begin{tabular}{lrrrrr}
		\toprule
		Dataset & Seed 1 & Seed 2 & Seed 3 & \LeWM{} (ours) & \LeWM{} \citep{maes2026leworldmodel} \\
		\midrule
		Push-T    & 93.0 & 93.0 & 94.0 & 93.3 & 96.0 \\
		Two-Room & 84.0 & 85.0 & 85.0 & 84.7 & 87.0 \\
		OGB-Cube  & 69.0 & 70.0 & 73.0 & 70.7 & 74.0 \\
		\midrule
		\multicolumn{4}{l}{Overall success rate}
		& 82.9 & 85.7 \\
		\bottomrule
	\end{tabular}
\end{table}

Image inputs are converted to floating point and normalized with ImageNet
mean $(0.485,0.456,0.406)$ and standard deviation
$(0.229,0.224,0.225)$.
The $k$-NN, latent-mean, and random-projector comparisons are constrained to the
projector's training examples. 1,000 Push-T, Two-Room and OGB-Cube latents from $D_g$. In particular, the Two-Room and Cube baselines do not use all
hundreds of thousands of available positive frames that these datasets have to offer.

\section{What changes in representation space?}
\begin{figure}[h]
	\centering
	\includegraphics[width=100mm]{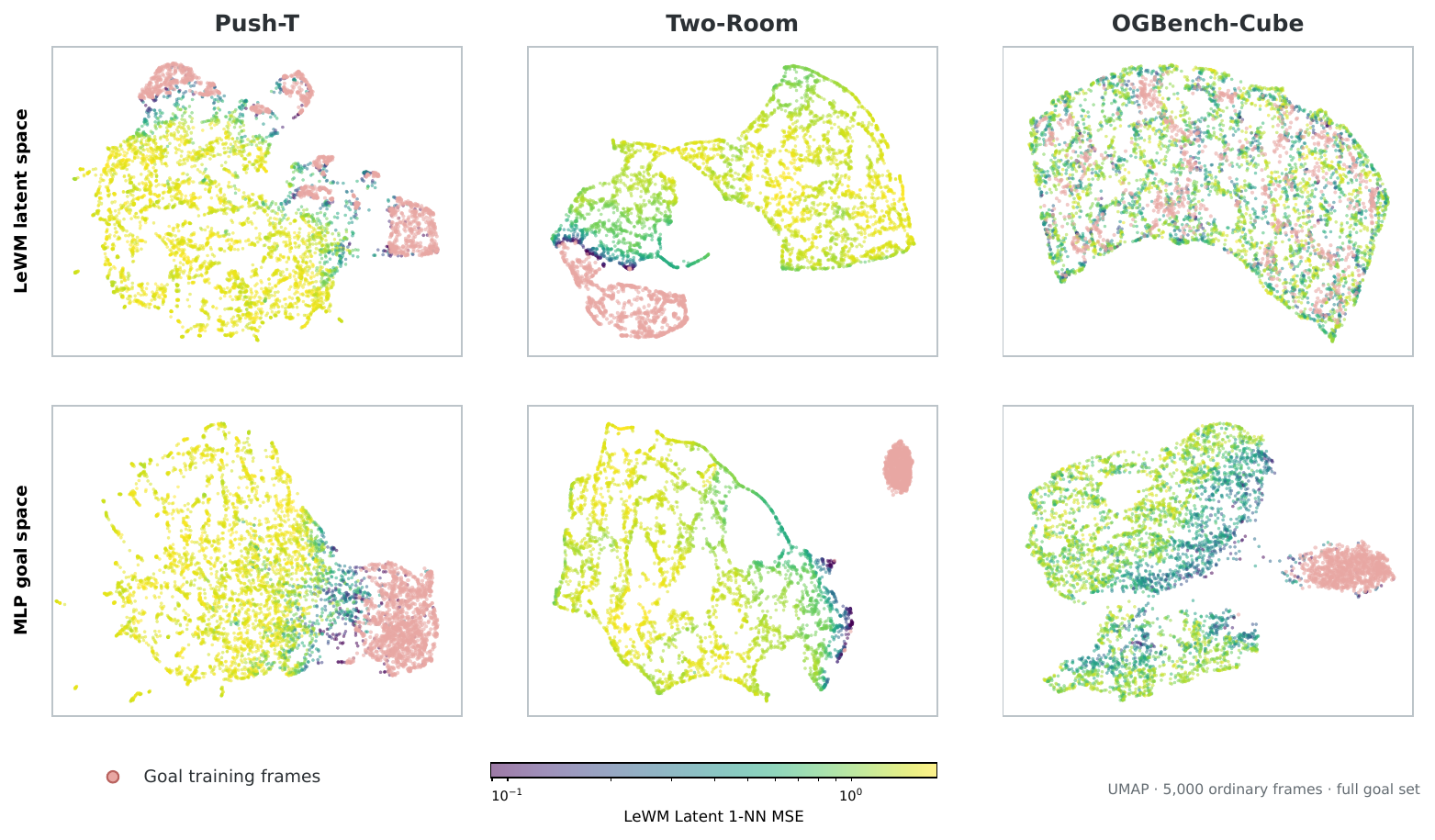}
	\caption{\textbf{Visualization of the Latent and Goal Space.} UMAP projections~\citep{mcinnes2018umap} of the latent and learned space. Red points show goal images. In addition, we color 5,000 ordinary training frames by their shortest latent distance to the goal set (the 1-NN cost). The coloring is carried over from the latent space
		(top) into the goal space (bottom) where the overall structure is maintained.}
	\label{fig:embedding}
\end{figure}

In Figure~\ref{fig:embedding}, we compare the  latent and goal space. The \LeWM{}
latent preserves many physical and visual variables for accurate next time step prediction, so latent goals vectors (red) may be spread across the representation space. Now, the projector contracts goals while ensuring broad variation among the dataset using SIGReg and dynamics losses. This is visible most strongly on Push-T and OGB-Cube. The same behaviour can be observed on Two-Room.

The coloring of ordinary frames encodes their latent 1-NN distance and is used for both spaces. The projection reorganizes states that were close to different individual goal examples around a common goal cluster and maintains the general structure.

\section{Limitations}
\label{app:limitations}

\paragraph{Data and Supervision.}
Learning goal invariances requires successful examples that capture the
variation permitted by the task. We identify these examples using simulator
information, although planning uses images only. The trajectory-based losses
also assume that recorded behavior progresses toward the goal and is
preferable to sampled or altered action sequences. However, these assumptions need not to
hold for every training sequence.

\paragraph{Model and Evaluation Scope.}
The projector cannot recover information discarded by the frozen encoder or
correct inaccurate dynamics predictions. Moreover, compactness and
regularization do not guarantee that every low-cost state is successful.
Our experiments cover three simulated tasks and three world-model seeds,
with a separate projector trained for each goal set. They demonstrate
generalization to new evaluation states within these tasks, while transfer
to unseen tasks, broader goal families, and real-world settings remains to
be evaluated.

\end{document}